\documentclass{article}
\usepackage{spconf,amsmath,amssymb,graphicx}
\usepackage{cite}
\usepackage{booktabs,multirow}
\usepackage[table]{xcolor}
\usepackage{algorithm}
\usepackage{algorithmic}
\usepackage{xurl}
\usepackage[hidelinks]{hyperref}
\usepackage{microtype}
\newcommand{\ci}[1]{_{\textcolor{gray}{\scriptscriptstyle #1}}}

\title{A-GRC: Active Geometric Risk Control for GUI Agent Grounding}
\name{\begin{tabular}{c}
Weile Gong$^{1}$, Zijian Lu$^{1}$, Jiahao Zheng$^{1}$, Yiping Zuo$^{1}$, Weijun Wang$^{2}$,\\
Xin He$^{1}$, Weibei Fan$^{1}$, Fu Xiao$^{1}$, Shi Jin$^{3}$
\end{tabular}}
\address{%
{\small $^{1}$Nanjing University of Posts and Telecommunications\quad $^{2}$Institute for AI Industry Research, Tsinghua University}\\[-1pt]
{\small $^{3}$National Mobile Communications Research Laboratory, Southeast University}\\[2pt]
{\scriptsize\ttfamily \{phare111, 18818732360, jiahaozheng2005\}@163.com, \{zuoyiping, xhe, wbfan, xiaof\}@njupt.edu.cn}\\[-2pt]
{\scriptsize\ttfamily wangweijun@air.tsinghua.edu.cn, jinshi@seu.edu.cn}
}

\begin{document}
\ninept
\maketitle

\begin{abstract}
Multimodal intelligence is shifting from passive perception toward autonomous control of live software interfaces, where graphical user interface (GUI) grounding serves as a safety-critical execution layer. However, frozen Vision-Language Models (VLMs) remain prone to silent localization failures on dense interfaces, while existing training-free scaling methods prioritize acquiring magnified views without verifying local visual evidence. We propose Active Geometric Risk Control (A-GRC), a training-free, calibration-free black-box framework for trustworthy, budget-aware GUI grounding. A-GRC turns complementary spatial-equivariance cropping and counterfactual local erasure into active visual evidence verification probes that expose erroneous priors as measurable geometric violations, aggregated via a non-compensatory Noisy-OR risk score to drive a single-parameter global Lagrangian controller. Across 3,388 ScreenSpot-Pro and MMBench-GUI L2-Advanced instances with Qwen3.5-9B, A-GRC raises ScreenSpot-Pro accuracy by 9.55\,pp over Direct, achieves 71.81\% pooled accuracy versus 71.55\% for BAMI, and cuts visual-token usage by 42.4\% and 45.4\% on the two benchmarks. Zero-tuning transfer to DeepSeek-V4.1-Flash further improves ScreenSpot-Pro accuracy by 23.66\,pp with comparable accuracy to BAMI (57.75\% vs.\ 58.25\%, $p=0.580$) using 42.3\% fewer visual API calls, confirming robust cross-backbone evidence verification.

\noindent\textbf{Code:} \url{https://github.com/phare111/A-GRC}
\end{abstract}

\section{Introduction}

Multimodal foundation models are transitioning from passive conversational assistants into interactive systems that operate live digital environments, spanning real-time full-duplex human-computer interaction, autonomous computer-use agents, and AI-assisted professional workflows such as 3D modeling, CAD, and creative design~\cite{wang2025opencua,chen2026jarvisgui,hu-etal-2025-os}.
Despite rapid progress in high-level planning and multimodal dialogue, executing any decision inside real software ultimately converges on graphical user interface (GUI) grounding, which maps natural language intent and raw screen pixels to executable coordinates~\cite{wu2025guiactor,wang2026mmbenchgui}.
Grounding therefore forms the shared execution boundary between multimodal reasoning and real-world software actions, placing operational safety, robust reasoning, and visual evidence verification at the center of trustworthy multimodal intelligence.

Frozen black-box Vision-Language Models (VLMs), however, remain prone to localization errors on dense, high-resolution workspaces packed with tiny icons, nested menus, and visually similar controls~\cite{li2025screenspotpro,li2026screenhaystack}.
Because downstream actions execute directly on screen coordinates, even a minor spatial offset can turn a routine command into an irreversible operational hazard, such as triggering a destructive toolbar button, altering an unintended 3D layer or engineering parameter, or confirming a wrong system dialog.
Worse still, raw coordinate outputs carry no quantitative signal of visual support or reliability, allowing confident hallucinations to pass silently into execution.

\begin{figure}[t]
\centering
\includegraphics[width=\columnwidth]{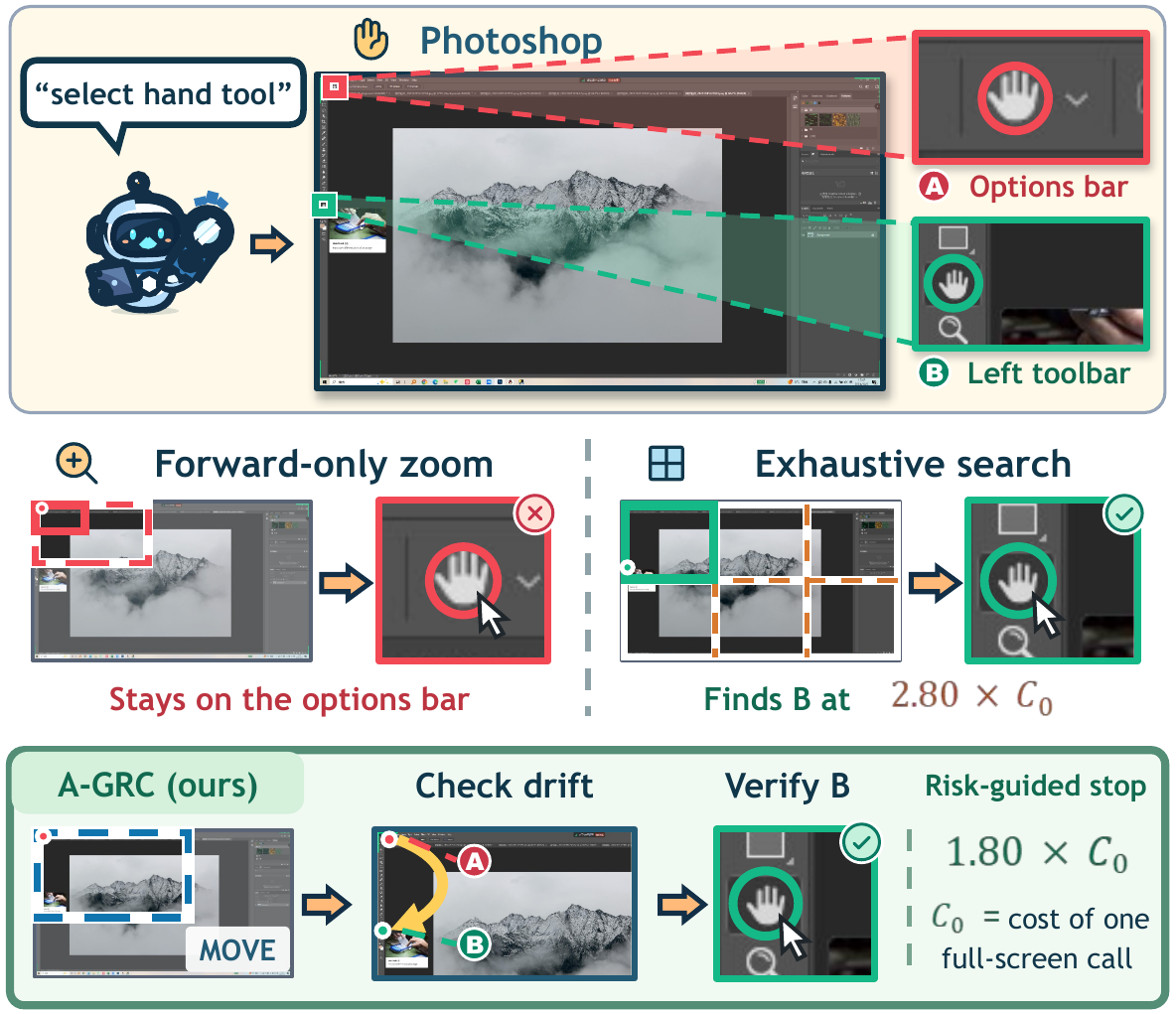}
\caption{Motivation on a real ScreenSpot-Pro Photoshop task for ``select hand tool''. Forward-only zooming stays trapped on the options-bar hand icon (A), whereas exhaustive search finds the left-toolbar target (B) at $2.80\times C_0$ (10,096 tokens). A-GRC probes spatial drift via \texttt{MOVE}, verifies B, and stops via geometric risk at $1.80\times C_0$ (6,482 tokens), saving 35.8\% visual tokens.}
\label{fig:teaser}
\vspace{-8pt}
\end{figure}

\begin{figure*}[t]
\centering
\includegraphics[width=\textwidth]{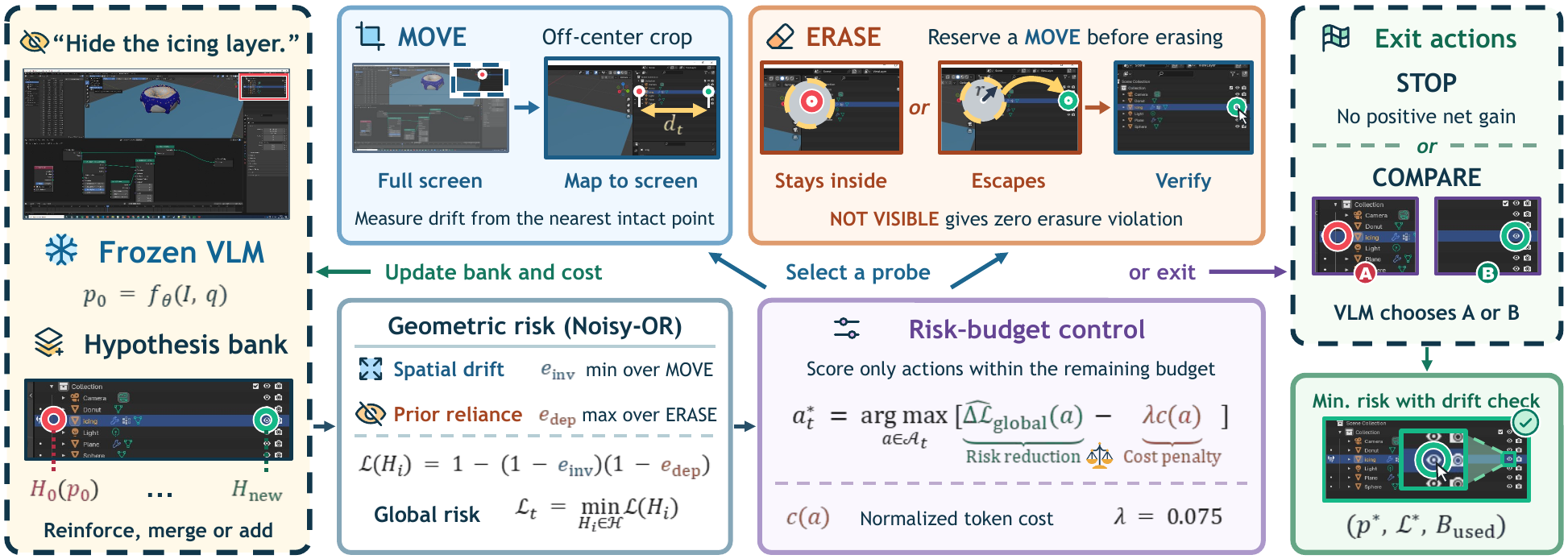}
\caption{Closed-loop architecture of Active Geometric Risk Control (A-GRC), illustrated on a real Blender task (``Hide the icing layer.''). Starting from the frozen VLM prediction $p_0\!=\!f_\theta(I,q)$ and hypothesis bank $\mathcal{H}$, A-GRC iteratively selects complementary visual probes (\texttt{MOVE} and budget-reserved \texttt{ERASE}), updates non-compensatory Noisy-OR risk $\mathcal{L}_t$, and optimizes a global Lagrangian risk--budget controller to continue probing or exit (\texttt{STOP}/\texttt{COMPARE}) with $(p^*, \mathcal{L}^*, B_{\mathrm{used}})$.}
\label{fig:overview}
\vspace{-8pt}
\end{figure*}

Existing training-free test-time scaling methods mitigate resolution bottlenecks through multi-view cropping~\cite{zhang2026mvp,wu2025dimogui}, hierarchical visual search~\cite{li2025screenspotpro,liu2026drsgui}, and candidate selection~\cite{luo2025regionfocus,zhang2026bami}.
However, these pipelines prioritize acquiring magnified views while leaving visual evidence verification and localization risk unaddressed.
Unidirectional zooming can reinforce erroneous local priors, while exhaustive multi-region search incurs heavy visual-token overhead without signaling whether a prediction is trustworthy, as illustrated in Fig.~\ref{fig:teaser}.
Meanwhile, prior work on geometric risk control~\cite{gong2026geometricriskcontrolvisionlanguage} showed that probing frozen black-box VLMs across transformed views exposes prediction instability, yet passive formulations rely on fixed view schedules primarily for selective release filtering and leave active error recovery and compute regulation open.

We introduce Active Geometric Risk Control (A-GRC), a black-box framework requiring neither retraining nor calibration for trustworthy, budget-aware GUI grounding.
A-GRC reframes visual interventions as active evidence verification probes: spatial shifts test whether predicted coordinates remain consistent with local visual structure, while counterfactual local erasure tests whether the model genuinely relies on visual evidence at the predicted widget.
By converting geometric feedback into an explicit risk objective, A-GRC forms a unified closed-loop controller (Fig.~\ref{fig:overview}) that actively recovers from misleading priors, halts early on verified targets, and surfaces residual risk under explicit visual-token budgets.

Our main contributions are threefold:

\begin{itemize}
\setlength{\itemsep}{1pt}
\setlength{\parskip}{0pt}
\item \textbf{Active Geometric Evidence Verification.} We quantify black-box GUI grounding reliability via complementary spatial-equivariance and counterfactual-erasure probes, combining their geometric violations into a non-compensatory risk score with zero retraining or calibration data.
\item \textbf{Unified Risk--Budget Control.} We design a single-parameter global Lagrangian controller that couples active error recovery, early stopping, and comparative adjudication under exact visual-token accounting.
\item \textbf{Cross-Backbone Validation.} Across 4,969 model--instance evaluations, comprising 3,388 Qwen3.5-9B~\cite{qwen3.5} instances on ScreenSpot-Pro~\cite{li2025screenspotpro} and MMBench-GUI L2-Advanced~\cite{wang2026mmbenchgui} plus 1,581 DeepSeek-V4.1-Flash~\cite{deepseekai2026deepseekv41flashpushinglimitskv} transfers, A-GRC reaches 71.81\% pooled accuracy on Qwen3.5-9B, gains 23.66\,pp on DeepSeek-V4.1-Flash, and cuts token cost by up to 45.4\%.
\end{itemize}

\section{Related Work}

\subsection{Training-Free GUI Grounding}

While GUI-specific pretraining improves element localization~\cite{cheng-etal-2024-seeclick}, recent methods exploit frozen VLMs at inference time via attention maps~\cite{xu2025tag} or visual input transformations.
RegionFocus~\cite{luo2025regionfocus} and DiMo-GUI~\cite{wu2025dimogui} refine predictions by progressive local zooming, MVP~\cite{zhang2026mvp} clusters attention-guided crops, and ScreenSeekeR~\cite{li2025screenspotpro} and DRS-GUI~\cite{liu2026drsgui} run iterative or tree-structured region search.
BAMI~\cite{zhang2026bami} combines coarse-to-fine focusing, region masking, and candidate selection to mitigate precision and ambiguity biases.
Unlike BAMI, which masks regions primarily to elicit new proposals, A-GRC pairs counterfactual erasure with cropping equivariance as dual geometric risk signals guiding both error recovery and risk ranking under an explicit token budget.

\subsection{Geometric Reliability and Adaptive Inference}

Selective classification~\cite{geifman2017selective} and conformal risk control~\cite{angelopoulos2024conformal} trade coverage for reliability using calibration data, summarized by the area under the risk--coverage curve (AURC)~\cite{zhou2025aurc}.
Recent GUI reliability methods read coordinate-token probabilities, as in PACE~\cite{li-etal-2026-many}, or rely on uncertainty calibration, conformal sets, and auxiliary guardians to abstain or escalate, as in SafeGround~\cite{wang2026safeground} and CORA~\cite{feng2026coraconformalriskcontrolledagents}.
Other works study absent-target abstention~\cite{li2026groundingme}, trained cursor-feedback refinement~\cite{zhao2026visualfeedback}, or passive geometric risk control across fixed views~\cite{gong2026geometricriskcontrolvisionlanguage}.
In contrast, A-GRC treats the frozen VLM as a strictly black-box image--coordinate oracle without logits, calibration data, or auxiliary models, embedding geometric feedback into a single-parameter Lagrangian controller for active recovery and budget control.

\section{Methodology}

Given a screenshot $I$, instruction $q$, and frozen black-box VLM $f_\theta$, let $C_0(I)$ be the native visual-token count of $I$ and $B = \beta C_0(I)$ the visual-token budget.
Starting from $p_0 = f_\theta(I, q)$ (Fig.~\ref{fig:overview}), A-GRC maintains a spatial hypothesis bank $\mathcal{H} = \{H_0, H_1, \dots\}$ and runs a calibration-free closed-loop controller returning an accurate coordinate $p^* \in [0,1]^2$ and ordinal risk score $\mathcal{L}^* \in [0,1]$.

\subsection{Complementary Visual Interventions and Hypothesis Bank}

To verify visual evidence and expose latent localization errors under black-box access, A-GRC probes candidate hypotheses via two complementary geometric interventions.

\textbf{Spatial-Equivariance Cropping.}
Given a hypothesis cluster $H_i$ centered at $p_i$ and a crop scale $s$ drawn from a coarse-to-fine schedule $\mathcal{S} = \{s_1 > \dots > s_K\}$, the \texttt{MOVE} operator constructs a context-preserving off-center crop $\mathcal{C}(I, p_i, s, m)$ with symmetric margin $m$, queries $f_\theta$, and applies the exact inverse affine transform $\Phi_t^{-1}$ to map the prediction back to full-screen space:
\[\tilde{p}_t = \Phi_t^{-1}\!\Big(f_\theta\big(\mathcal{C}(I, p_i, s, m),\, q\big)\Big).\]
To preserve consistent spatial granularity across 1080p and 4K interfaces, we align spatial tolerance with the native vision-token grid of $I$ via
$\tau(I) = \mathrm{clip}\!\left(C_0(I)^{-1/2},\, \tau_{\min},\, \tau_{\max}\right)$,
corresponding to roughly one native vision patch.
Let $d_t = \min_{p \in \mathcal{P}_i} \|\tilde{p}_t - p\|_2$ denote the distance from $\tilde{p}_t$ to the corroborated intact points $\mathcal{P}_i$ of $H_i$, and let $\rho(I) = \max(\rho_{\min}, \gamma\,\tau(I))$ define the cluster merge radius.
When $d_t \le \rho(I)$, $\tilde{p}_t$ reinforces $H_i$ and updates $p_i$ through a fine-scale-weighted medoid, switching to the coordinate-wise median once at least three zoomed views agree.
Otherwise, $\tilde{p}_t$ merges into a matching nearby cluster or spawns a new cluster in $\mathcal{H}$ with incremented jump depth.

\textbf{Counterfactual Local Erasure.}
Spatial equivariance verifies local stability, whereas falsifying predictions anchored to erroneous local or positional priors requires testing counterfactual dependence on local visual evidence.
Let $\mathcal{E}(I, p_i, r)$ denote the counterfactual screenshot obtained by visually neutralizing the local patch of half-width $r$ around $p_i$ using the surrounding border-ring median color with light seam blur.
Querying $f_\theta$ while permitting explicit abstention yields
\[y_{\mathrm{erase}} = f_\theta\big(\mathcal{E}(I, p_i, r),\, q\big) \in \{\texttt{NOT\_VISIBLE}\} \cup [0,1]^2.\]
When the model outputs a coordinate $p_{\mathrm{erase}}$ satisfying the radial escape condition $d_e = \|p_{\mathrm{erase}} - p_i\|_2 > r$, A-GRC registers the escaped candidate $H_{\mathrm{new}}(p_{\mathrm{erase}})$ and verifies it via a pre-reserved intact \texttt{MOVE} at exploration scale $s_{\mathrm{exp}} \in \mathcal{S}$.
Coupling erasure with its reserved verification forms the compound exploration action $\texttt{ERASE}\!\to\!\texttt{MOVE}$, ensuring that an escaped candidate is confirmed before entering the risk comparison.

\subsection{Non-Compensatory Geometric Risk Formulation}

A-GRC translates responses from both intervention channels into directional violation scores in $[0,1]$, where higher values denote stronger evidence of grounding failure.

For a \texttt{MOVE} probe on $H_i$, the spatial-equivariance violation is
\begin{equation}
e_{\mathrm{inv}}^{(t)} = 1 - \exp\!\left(-\frac{d_t^2}{2\,\tau(I)^2}\right),
\label{eq:e_inv}
\end{equation}
which approaches $0$ when predictions track shifted visual evidence and saturates toward $1$ under severe drift or invalid outputs.
For an \texttt{ERASE} probe yielding distance $d_e = \|p_{\mathrm{erase}} - p_i\|_2$ upon returning a coordinate, the counterfactual dependency violation is
\begin{equation}
e_{\mathrm{dep}}^{(t)} =
\begin{cases}
0, & \text{if } \texttt{NOT\_VISIBLE}, \\
\exp\!\left(-\dfrac{d_e^2}{2\,r^2}\right), & \text{if } \texttt{LOCATED}.
\end{cases}
\label{eq:e_dep}
\end{equation}
Persisting inside the erased neighborhood yields high $e_{\mathrm{dep}}^{(t)}$, exposing reliance on non-local priors over local visual evidence.

Across probes on $H_i$, we aggregate $e_{\mathrm{inv}}(H_i) = \min_k e_{\mathrm{inv}}^{(k)}$, initialized to $1$ before any \texttt{MOVE}, and $e_{\mathrm{dep}}(H_i) = \max_k e_{\mathrm{dep}}^{(k)}$, initialized to $0$ prior to observing an erasure violation.
Retaining the minimum equivariance violation preserves confirmation obtained at an informative context scale and prevents tight-crop context loss from triggering unnecessary intervention. We validate this design against latest-scale aggregation in Section~\ref{sec:ablation}.
We then aggregate both channels through a non-compensatory Noisy-OR operator to form cluster risk and global system risk:
\begin{equation}
\begin{aligned}
\mathcal{L}(H_i) &= 1 - \big(1 - e_{\mathrm{inv}}(H_i)\big)\big(1 - e_{\mathrm{dep}}(H_i)\big), \\
\mathcal{L}_t &= \min_{H_i \in \mathcal{H}} \mathcal{L}(H_i).
\end{aligned}
\label{eq:noisy_or}
\end{equation}
This non-compensatory formulation yields an ordinal risk score in which a severe violation in either channel directly elevates $\mathcal{L}(H_i)$.

\subsection{Global Lagrangian Risk--Budget Controller}

At each outer step $t \le T_{\max}$, A-GRC selects an action from the feasible set $\mathcal{A}_t = \{\texttt{STOP},\, \texttt{MOVE},\, \texttt{ERASE}\!\to\!\texttt{MOVE},\, \texttt{COMPARE}\}$ within the remaining budget by maximizing a single-parameter Lagrangian objective:
\begin{equation}
a_t^* = \arg\max_{a \in \mathcal{A}_t} \Big[\widehat{\Delta\mathcal{L}}_{\mathrm{global}}(a) - \lambda\, c(a)\Big],
\label{eq:lagrangian}
\end{equation}
where $c(a) = \mathrm{tok}(a) / C_0(I)$ denotes the normalized visual-token cost of action $a$ under the backbone's native vision preprocessor, and $\lambda > 0$ is the sole risk--budget trade-off parameter.
The \texttt{STOP} action carries zero gain and zero cost, inducing automatic early stopping once further probing no longer justifies its token cost.

\textbf{Global Risk Projection for \texttt{MOVE}.}
For each cluster $H_i$, only the next finer scale $s < s_{\mathrm{prev}}(H_i)$ in $\mathcal{S}$ is evaluated.
By Eq.~(\ref{eq:noisy_or}), driving $e_{\mathrm{inv}}(H_i)$ to $0$ yields an exact maximum risk drop of $\mathcal{L}(H_i) - e_{\mathrm{dep}}(H_i) = e_{\mathrm{inv}}(H_i)\big(1 - e_{\mathrm{dep}}(H_i)\big)$.
Scaling this headroom gives expected local gain $\hat{\delta}_i(s) = e_{\mathrm{inv}}(H_i)\big(1 - e_{\mathrm{dep}}(H_i)\big)\, g_{\mathrm{res}}(s)\, p_{\mathrm{in}}(s, \sigma_i)$, where $g_{\mathrm{res}}(s) = 1 - s / s_{\mathrm{prev}}$ (or $1$ on the initial \texttt{MOVE}) measures refinement gain and $p_{\mathrm{in}}(s, \sigma_i) = 1 - \exp\!\big(-(ms)^2 / (2\sigma_i^2)\big)$ estimates target retention under spread $\sigma_i$, initialized at $\sigma_0$ and updated to $\max(d_t, \sigma_{\min})$ after each \texttt{MOVE}.
Because improving a non-leading cluster lowers $\mathcal{L}_t$ only once its updated risk falls below $\mathcal{L}_t$, we project local gain into global risk reduction:
\begin{equation}
\widehat{\Delta\mathcal{L}}_{\mathrm{global}}\big(\texttt{MOVE}(H_i, s)\big) = \Big[\hat{\delta}_i(s) - \big(\mathcal{L}(H_i) - \mathcal{L}_t\big)\Big]_+,
\label{eq:move_gain}
\end{equation}
where $[x]_+ = \max(0, x)$.

\textbf{Compound Exploration and Comparative Adjudication.}
To challenge the lowest-risk un-erased cluster, prioritizing $H_0$ first, the compound action \texttt{ERASE}$\to$\texttt{MOVE} pairs expected escape gain with its full reserved verification cost:
\begin{equation}
\begin{aligned}
\widehat{\Delta\mathcal{L}}_{\mathrm{global}}(\texttt{ERASE}\!\to\!\texttt{MOVE}) &= \eta\,\mathcal{L}_t, \\
c(\texttt{ERASE}\!\to\!\texttt{MOVE}) &= 1 + c(\texttt{MOVE}_{s_{\mathrm{exp}}}),
\end{aligned}
\label{eq:explore}
\end{equation}
with escape yield $\eta \in (0,1)$.
Finally, when fine verification leaves two distinct intact clusters $(H_a, H_b)$ with comparable risk, or when a leader drifts $\ge 2$ hops from $H_0$ under $\mathcal{L}_t\!<\!0.5$, A-GRC considers terminal \texttt{COMPARE}$(H_a, H_b)$ on side-by-side crops at scale $s_{\mathrm{cmp}}$ with gain $\alpha_{\mathrm{cmp}}\,\mathcal{L}(H_a)\,[1 - (\mathcal{L}(H_b)-\mathcal{L}(H_a))/\delta_{\mathrm{cmp}}]_+$.
If uninvoked inside the loop, a budget-guarded post-loop check can run \texttt{COMPARE} when a viable rival exists within $B{-}C$ and either $\ge 2$-hop drift ($\mathcal{L}^*\!<\!0.5$) holds or a newly eligible pair yields positive net gain.
Algorithm~\ref{alg:agrc} outlines the complete procedure returning $(p^*, \mathcal{L}^*, B_{\mathrm{used}})$.

\begin{algorithm}[t]
\caption{Active Geometric Risk Control (A-GRC)}
\label{alg:agrc}
\begin{algorithmic}[1]
\REQUIRE Image $I$, query $q$, frozen $f_\theta$, budget $B=\beta C_0(I)$, slope $\lambda$
\ENSURE Coordinate $p^*$, bank risk $\mathcal{L}^*$, cost $B_{\mathrm{used}}$
\STATE Initialize $p_0 \leftarrow f_\theta(I, q)$, $\mathcal{H} \leftarrow \{H_0(p_0)\}$, and $C \leftarrow C_0(I)$
\FOR{$t = 1$ to $T_{\max}$}
    \STATE Compute $\mathcal{L}(H_i), \mathcal{L}_t$ (Eq.~\ref{eq:noisy_or}) and feasible $\mathcal{A}_t$ within $B-C$
    \STATE $a_t^* \leftarrow \arg\max_{a \in \mathcal{A}_t} [\widehat{\Delta\mathcal{L}}_{\mathrm{global}}(a) - \lambda c(a)]$ (Eqs.~\ref{eq:lagrangian}--\ref{eq:explore})
    \STATE \textbf{if} $a_t^* = \texttt{STOP}$ \textbf{then break}
    \STATE \textbf{if} $a_t^* = \texttt{COMPARE}(H_a, H_b)$ \textbf{then} update $C$, pick $H_{\mathrm{win}}$, \textbf{return} $(p_{\mathrm{win}}, \mathcal{L}_t, C)$
    \STATE Execute $a_t^*$ and update $C$, violations (Eqs.~\ref{eq:e_inv}--\ref{eq:e_dep}), and $\mathcal{H}$
\ENDFOR
\STATE $H^*\!\leftarrow\!\arg\min_i \mathcal{L}(H_i)$, $p^*\!\leftarrow\!\mathrm{center}(H^*)$, $\mathcal{L}^*\!\leftarrow\!\mathcal{L}(H^*)$. If viable $H_{\mathrm{rival}}$ fits $B{-}C$ with $\ge 2$-hop drift ($\mathcal{L}^*\!<\!0.5$) or net gain $>0$, run \texttt{COMPARE}$(H^*, H_{\mathrm{rival}})$, update $C$, $p^*\!\leftarrow\!p_{\mathrm{win}}$. \textbf{Return} $(p^*, \mathcal{L}^*, C)$
\end{algorithmic}
\end{algorithm}
\vspace{-4pt}

\begin{table*}[t]
\centering
\caption{Main comparison on full ScreenSpot-Pro and MMBench-GUI L2-Advanced using frozen Qwen3.5-9B under a unified $3\,C_0$ visual-token budget. Gray subscripts denote screenshot-grouped 95\% bootstrap CI half-widths. Best and second-best values among test-time methods are \textbf{bolded} and \underline{underlined}.}
\label{tab:main}
\vspace{2pt}
\footnotesize
\renewcommand{\arraystretch}{0.91}
\setlength{\tabcolsep}{4.2pt}
\begin{tabular}{l c c c c c c c}
\toprule
\multirow{2}{*}{\textbf{Method}} & \multicolumn{2}{c}{\textbf{ScreenSpot-Pro ($N\!=\!1{,}581$)}} & \multicolumn{2}{c}{\textbf{MMBench-GUI L2-Adv ($N\!=\!1{,}807$)}} & \multicolumn{3}{c}{\textbf{Overall ($N\!=\!3{,}388$)}} \\
\cmidrule(lr){2-3} \cmidrule(lr){4-5} \cmidrule(lr){6-8}
 & \textbf{Acc (\%)} $\uparrow$ & \textbf{Tok ($\times C_0$)} $\downarrow$ & \textbf{Acc (\%)} $\uparrow$ & \textbf{Tok ($\times C_0$)} $\downarrow$ & \textbf{Acc (\%)} $\uparrow$ & \textbf{Tok} $\downarrow$ & \textbf{Gain/$\Delta C_0$} $\uparrow$ \\
\midrule
\multicolumn{8}{l}{\textit{Base and Controlled Schedules}} \\
Direct & $55.79\ci{2.4}$ & 5,711 (1.00$\times$) & $76.87\ci{2.1}$ & 2,951 (1.00$\times$) & 67.03 & 1.00$\times$ & -- \\
Fixed MOVE$\to$ERASE & $58.25\ci{2.4}$ & 14,650 (2.56$\times$) & $76.31\ci{2.1}$ & 7,561 (2.56$\times$) & 67.89 & 2.56$\times$ & 0.55 \\
Fixed ERASE$\to$MOVE & $58.70\ci{2.3}$ & 14,650 (2.56$\times$) & $75.65\ci{2.1}$ & 7,561 (2.56$\times$) & 67.74 & 2.56$\times$ & 0.45 \\
Random MOVE/ERASE & $58.38\ci{2.3}$ & 13,030 (2.28$\times$) & $76.92\ci{2.0}$ & 6,657 (2.26$\times$) & 68.27 & 2.27$\times$ & 0.98 \\
\midrule
\multicolumn{8}{l}{\textit{External Training-Free Baselines}} \\
RegionFocus (ICCV'25)~\cite{luo2025regionfocus} & $57.87\ci{2.4}$ & 11,258 (2.01$\times$) & $74.93\ci{2.1}$ & 5,763 (1.99$\times$) & 66.97 & 2.00$\times$ & $-0.06$ \\
ScreenSeekeR (ACM MM'25)~\cite{li2025screenspotpro} & $62.18\ci{2.4}$ & 10,521 (1.84$\times$) & $75.71\ci{2.0}$ & 5,431 (1.84$\times$) & 69.39 & 1.84$\times$ & 2.81 \\
DiMo-GUI (EMNLP'25)~\cite{wu2025dimogui} & $63.06\ci{2.3}$ & \textbf{7,674 (1.34$\times$)} & $75.87\ci{2.1}$ & \textbf{3,943 (1.34$\times$)} & 69.89 & \textbf{1.34$\times$} & \underline{8.42} \\
BAMI (CVPR'26)~\cite{zhang2026bami} & $\underline{64.71}\ci{2.4}$ & 15,823 (2.77$\times$) & $\mathbf{77.53}\ci{2.0}$ & 8,124 (2.75$\times$) & \underline{71.55} & 2.76$\times$ & 2.57 \\
\midrule
\rowcolor{gray!10}
\textbf{A-GRC (Ours)} & $\mathbf{65.34}\ci{2.3}$ & \underline{9,118 (1.61$\times$)} & $\underline{77.48}\ci{2.0}$ & \underline{4,433 (1.51$\times$)} & \textbf{71.81} & \underline{1.55$\times$} & \textbf{8.62} \\
\bottomrule
\end{tabular}
\vspace{-6pt}
\end{table*}

\section{Experiments}

\subsection{Experimental Setup and Evaluation Metrics}

\textbf{Benchmarks and Implementation Details.}
We evaluate A-GRC on full \textbf{ScreenSpot-Pro}~\cite{li2025screenspotpro} across 23 high-resolution professional desktop applications and \textbf{MMBench-GUI L2-Advanced}~\cite{wang2026mmbenchgui} across six platforms, totaling 3,388 instances.
All nine methods run on frozen Qwen3.5-9B~\cite{qwen3.5} under a hard $B = 3\,C_0(I)$ visual-token budget with zero API failures and zero per-instance budget violations (max $2.997\,C_0$).
All A-GRC settings are derived from geometric priors and frozen globally across benchmarks and backbones: $\mathcal{S} = \{0.60, 0.45, 0.35\}$, $m = 0.50$, $[\tau_{\min}, \tau_{\max}] = [0.014, 0.028]$, $\rho_{\min} = 0.025$, $\gamma = 1.5$, $r = 0.045$, $s_{\mathrm{exp}} = 0.45$, $\sigma_0 = 0.18$, $\sigma_{\min} = 0.01$, $\eta = 0.34$, $T_{\max} = 5$, $s_{\mathrm{cmp}} = 0.24$, $\alpha_{\mathrm{cmp}} = 0.25$, $\delta_{\mathrm{cmp}} = 0.40$, and $\lambda = 0.075$ (details in Appendix~\ref{app:impl}).

\textbf{Baselines.}
We compare against eight training-free baselines under the identical backbone and $3\,C_0$ budget: four \emph{Base and Controlled Schedules} (\texttt{Direct}, \texttt{Fixed} \texttt{MOVE$\to$ERASE}, \texttt{Fixed} \texttt{ERASE$\to$MOVE}, and \texttt{Random} \texttt{MOVE/ERASE}), plus four \emph{External Baselines} (\texttt{RegionFocus}~\cite{luo2025regionfocus}, \texttt{ScreenSeekeR}~\cite{li2025screenspotpro}, \texttt{DiMo-GUI}~\cite{wu2025dimogui}, and \texttt{BAMI}~\cite{zhang2026bami}).

\textbf{Metrics.}
We report \textbf{Acc} (Point-in-Box accuracy with screenshot-grouped 95\% bootstrap CI half-widths as gray subscripts), \textbf{Tok} (mean visual tokens and mean per-instance ratio $\mathbb{E}[T/C_0]$ under Qwen's \texttt{smart\_resize}, including Step-0), and \textbf{Gain/$\Delta C_0$} (accuracy gain over \texttt{Direct} per extra $C_0$).
Selective risk control is evaluated via \textbf{AURC} ($10^{-3}$)~\cite{zhou2025aurc} and \textbf{Acc@50}, with paired accuracy significance tested by two-sided exact McNemar tests.

\subsection{Main Comparison}

\begin{figure*}[t]
\centering
\includegraphics[width=\textwidth]{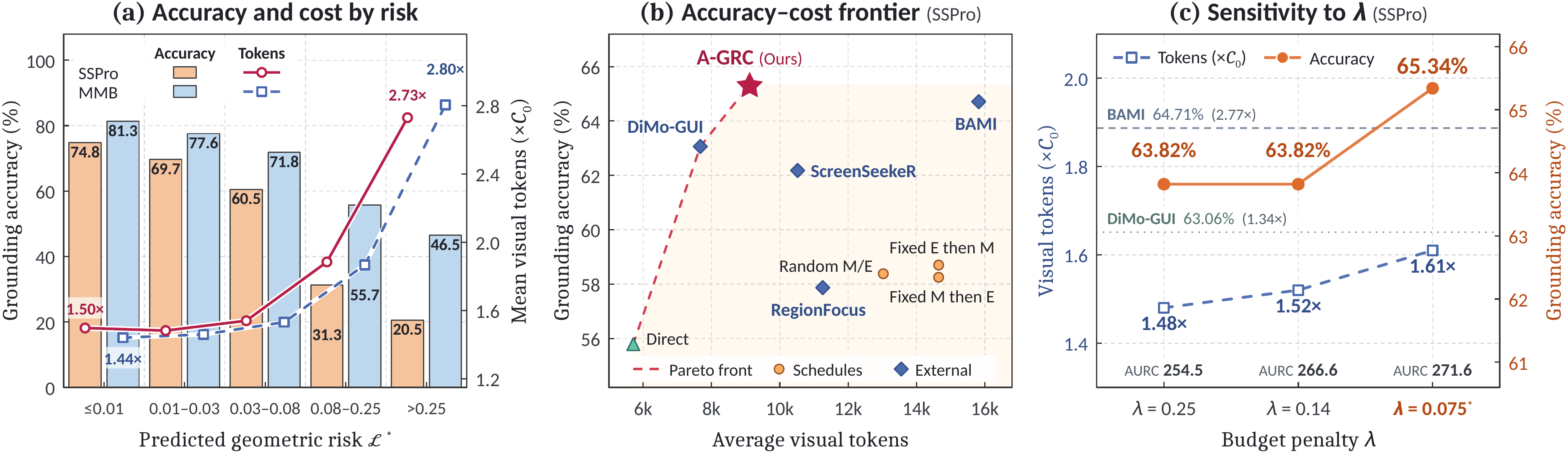}
\caption{Mechanism analyses across ScreenSpot-Pro and MMBench-GUI L2-Advanced. \textbf{(a)} Stratifying all 3,388 instances by A-GRC's final geometric risk $\mathcal{L}^*$ reveals monotonic accuracy degradation paired with rising visual-token allocation on both benchmarks. \textbf{(b)} Empirical accuracy--budget Pareto comparison of all nine methods on ScreenSpot-Pro, where A-GRC achieves higher observed accuracy than \texttt{BAMI} with 42.4\% fewer tokens. \textbf{(c)} Dedicated $\lambda$-sensitivity analysis on ScreenSpot-Pro showing monotonic budget scaling with non-decreasing accuracy, with the default $\lambda\!=\!0.075^*$ highlighted.}
\label{fig:mechanism}
\vspace{-10pt}
\end{figure*}

Table~\ref{tab:main} reveals three structural advantages of closed-loop geometric risk control over open-loop visual scaling.
First, comparing A-GRC against the controlled schedules (\texttt{Fixed} and \texttt{Random} \texttt{MOVE/ERASE}) isolates the role of active decision control: executing the exact same geometric operators without risk feedback incurs 46\%--65\% higher mean normalized cost yet lags behind A-GRC by roughly 4\,pp in overall accuracy.
Second, across external baselines, the two benchmarks expose opposite failure modes of risk-blind scaling.
On moderate-resolution multi-platform screens (MMBench-GUI L2-Advanced), five of seven non-\texttt{Direct} baselines drop below single-pass \texttt{Direct} inference because mandatory cropping discards global layout context.
By halting early once local visual support is verified, A-GRC avoids this over-zooming penalty, significantly outperforming \texttt{RegionFocus}, \texttt{ScreenSeekeR}, and \texttt{DiMo-GUI} (all $p\!<\!0.013$, full pairwise tests in Appendix~\ref{app:stats}) with comparable accuracy to \texttt{BAMI} (1,400 vs.\ 1,401 hits, $p\!=\!1.000$) at \textbf{45.4\% lower token cost}.
On high-resolution professional desktops (ScreenSpot-Pro), where forward-only zoomers stall on false spatial priors, A-GRC achieves the highest point accuracy (65.34\% vs.\ 64.71\% for \texttt{BAMI}, $p\!=\!0.399$), significantly beating \texttt{Direct} and every non-\texttt{BAMI} external baseline (all $p\!<\!0.004$) while cutting tokens by \textbf{42.4\%} relative to \texttt{BAMI}.
Across both benchmarks combined, A-GRC achieves the highest pooled accuracy (71.81\% vs.\ 71.55\%) and \textbf{3.4$\times$ higher overall gain per extra token budget} than \texttt{BAMI}.
Third, beyond localization accuracy, A-GRC delivers calibration-free selective risk scores absent from external baselines, attaining an AURC of $271.6\!\times\!10^{-3}$ (75.19\% Acc@50) on ScreenSpot-Pro and $199.7\!\times\!10^{-3}$ (81.31\% Acc@50) on MMBench-GUI.
On ScreenSpot-Pro, this improves AURC by 75.0 points over random ordering (346.6) and outperforms open-loop multi-view dispersion from \texttt{Fixed}/\texttt{Random} schedules (377.0/331.1 on their own outputs, or 303.5 with 69.24\% Acc@50 on A-GRC outputs).

\begin{table}[t]
\centering
\caption{Fine-grained accuracy (\%) on ScreenSpot-Pro by domain, element type, and all four CAD applications (RF: RegionFocus, SS: ScreenSeekeR, DiMo: DiMo-GUI). Best and second-best are \textbf{bolded} and \underline{underlined}.}
\label{tab:breakdown}
\vspace{2pt}
\scriptsize
\renewcommand{\arraystretch}{0.91}
\setlength{\tabcolsep}{2.2pt}
\begin{tabular}{l c c c c c c}
\toprule
\textbf{Subset ($n$)} & \textbf{Direct} & \textbf{RF} & \textbf{SS} & \textbf{DiMo} & \textbf{BAMI} & \textbf{A-GRC} \\
\midrule
CAD (261) & 35.25 & 34.48 & 41.76 & \underline{44.83} & 44.44 & \textbf{49.81} \\
OS (196) & 53.57 & 65.31 & 66.33 & 67.35 & \underline{67.86} & \textbf{68.88} \\
Creative (341) & 55.43 & 56.30 & 58.65 & 59.82 & \underline{61.88} & \textbf{63.05} \\
Dev (299) & 56.19 & 59.87 & \underline{66.22} & 64.21 & \textbf{67.56} & 65.22 \\
Office (230) & 76.96 & 80.87 & \underline{84.35} & \textbf{84.78} & 83.91 & \underline{84.35} \\
Scientific (254) & 59.45 & 55.12 & 59.84 & 61.81 & \textbf{66.14} & \underline{64.57} \\
\midrule
Text (977) & 68.37 & 69.50 & 72.98 & 74.72 & \underline{76.25} & \textbf{77.07} \\
Icon (604) & 35.43 & 39.07 & 44.70 & 44.21 & \underline{46.03} & \textbf{46.36} \\
\midrule
\multicolumn{7}{l}{\textit{CAD Software Breakdown (261)}} \\
Inventor (70) & 21.43 & 22.86 & 34.29 & \underline{44.29} & 32.86 & \textbf{45.71} \\
SolidWorks (77) & 25.97 & 25.97 & 35.06 & 32.47 & \underline{38.96} & \textbf{44.16} \\
Vivado (80) & 65.00 & 62.50 & 63.75 & \underline{67.50} & \underline{67.50} & \textbf{70.00} \\
AutoCAD (34) & 14.71 & 11.76 & 20.59 & 20.59 & \textbf{26.47} & \underline{23.53} \\
\bottomrule
\end{tabular}
\vspace{-6pt}
\end{table}

\textbf{Fine-Grained and CAD Stress-Test Analysis.}
Table~\ref{tab:breakdown} disaggregates ScreenSpot-Pro across domains, widget types, and all four CAD suites.
Gains concentrate in icon-crowded workspaces (CAD, OS, Creative) and on tiny widgets under 0.05\% of screen area ($n\!=\!929$), where A-GRC lifts accuracy from 43.16\% to 55.01\%, ahead of \texttt{BAMI} (54.25\%) and \texttt{DiMo-GUI} (52.53\%).
Most strikingly, A-GRC excels on the hardest stress test in ScreenSpot-Pro, namely the CAD category (comprising 3D suites Inventor, SolidWorks, and AutoCAD plus Vivado), which exhibits the lowest \texttt{Direct} accuracy across all six domains on both backbones (35.25\% on Qwen3.5-9B and 21.46\% on DeepSeek-V4.1-Flash).
Unlike text-rich apps, CAD ribbons pack tiny, unlabeled, visually near-identical geometric icons for specialized operations (such as extrusion, rotation, datum planes, and constraint controls) beside cluttered workspaces, causing unidirectional zoomers (\texttt{RegionFocus}) to stall below \texttt{Direct}.
Under this regime, A-GRC ranks first on three of four CAD suites, leading Inventor ($+24.29$\,pp over \texttt{Direct}, $+12.86$\,pp over \texttt{BAMI}), SolidWorks ($+18.18$\,pp, $+5.19$\,pp over \texttt{BAMI}), and Vivado while placing second on AutoCAD.
In a representative SolidWorks case (``Reference datum plane'', Fig.~\ref{fig:s_cases}), both \texttt{Direct} and \texttt{BAMI} lock onto look-alike ribbon glyphs, whereas A-GRC detects drift via \texttt{MOVE}, escapes the false anchor via \texttt{ERASE}$\to$\texttt{MOVE}, and confirms the true control via \texttt{COMPARE}.
Paired ScreenSpot-Pro comparisons yield 199 \texttt{Direct} recoveries vs.\ 48 regressions and 62 wins vs.\ 52 losses over \texttt{BAMI}.
Two boundary patterns also emerge: \texttt{BAMI} edges ahead on Dev and Scientific at $1.83\times$ and $1.63\times$ domain tokens, while low-density Android screens in MMBench-GUI (87.89\% \texttt{Direct}) drop across every zoomer including A-GRC (82.54\%), consistent with context loss, whereas A-GRC leads MMBench-GUI Icons (73.78\%) and Linux and ties first on Windows.

\textbf{Cross-Backbone Generalization (DeepSeek-V4.1-Flash).}
Under zero-tuning transfer on full ScreenSpot-Pro with DeepSeek-V4.1-Flash-1017~\cite{deepseekai2026deepseekv41flashpushinglimitskv} (same control parameters, hard 5-call budget, $c(a)\!=\!1$ call per single-image request, $\tau\!=\!0.028$ anchored to its 1,024-token cap, zero budget violations), full-screen 4K compression creates a harsher bottleneck that amplifies active verification.
A-GRC gains $+23.66$\,pp over \texttt{Direct} ($p\!=\!6.1\!\times\!10^{-80}$, 413 recoveries vs.\ 39 regressions), significantly beats \texttt{ScreenSeekeR} and \texttt{RegionFocus}, edges above \texttt{DiMo-GUI} ($p\!=\!0.688$), and achieves comparable accuracy to \texttt{BAMI} (57.75\% vs.\ 58.25\%, $p\!=\!0.580$) with \textbf{42.3\% fewer calls} (2.75 vs.\ 4.76), again ranking first on Inventor (51.43\%, $+40.00$\,pp) and SolidWorks (36.36\%, $+33.76$\,pp).
Risk control transfers intact (68.35\% Acc@50, 86.3\% \emph{Easy} 1-step stop, Appendix~\ref{app:cross}).

\subsection{Controlled Ablation Study}
\label{sec:ablation}

\begin{table}[t]
\centering
\caption{Controlled single-factor ablation study on full ScreenSpot-Pro ($N\!=\!1{,}581$). AURC is scaled by $10^{3}$. Asterisks ($^*$) denote unadjusted two-sided exact McNemar $p\!<\!0.05$ relative to Full.}
\label{tab:ablation}
\vspace{1pt}
\footnotesize
\renewcommand{\arraystretch}{0.88}
\setlength{\tabcolsep}{3.4pt}
\begin{tabular}{l c c c c}
\toprule
\textbf{Variant} & \textbf{Acc (\%)} $\uparrow$ & \textbf{Acc@50} $\uparrow$ & \textbf{Tok} $\downarrow$ & \textbf{AURC} $\downarrow$ \\
\midrule
\rowcolor{gray!10}
\textbf{A-GRC (Full)} & \textbf{65.34} & 75.19 & 1.61$\times$ & 271.6 \\
w/o \texttt{ERASE}$\to$\texttt{MOVE} & 64.01$^*$ & 75.57 & 1.51$\times$ & 278.4 \\
w/o Noisy-OR (Avg.) & 64.14$^*$ & \textbf{75.82} & \textbf{1.50$\times$} & \textbf{266.6} \\
w/o Min Agg.\ (\texttt{latest}) & 63.88$^*$ & 74.94 & 1.65$\times$ & 273.1 \\
w/o Global $\Delta\mathcal{L}$ (Local) & 64.45 & 72.66 & 1.62$\times$ & 313.2 \\
\bottomrule
\end{tabular}
\vspace{-8pt}
\end{table}

Table~\ref{tab:ablation} reports independent live-API ablations on ScreenSpot-Pro relative to \textbf{A-GRC (Full)}, noting hosted-inference non-determinism at \texttt{temperature=0.0} (39/36 flips for \texttt{w/o COMPARE}, $p\!=\!0.818$):
\begin{itemize}
\setlength{\itemsep}{0.5pt}
\setlength{\parskip}{0pt}
\item \textbf{Counterfactual Erasure.} Removing \texttt{ERASE}$\to$\texttt{MOVE} lowers accuracy ($-1.33$\,pp, $p\!=\!0.020$) and worsens AURC ($+6.8$). Paired flips (48/27) split into 14/12 on the 150 triggered queries and 34/15 from non-determinism on non-triggered queries. Controlling for non-triggered prefixes shows \texttt{ERASE}'s unconfounded gain is risk ranking (prefix-matched AURC degrades from 271.6 to 277.9) and CAD escapes (Fig.~\ref{fig:s_cases}).
\item \textbf{Non-Compensatory Risk and Min Aggregation.} Linear averaging reflects an accuracy--ranking--cost trade-off: AURC and Acc@50 tighten while accuracy drops ($p\!=\!0.029$), as $e_{\mathrm{dep}}\!=\!0$ halves risk and \texttt{MOVE} headroom ($0.5\,e_{\mathrm{inv}}$), cutting \texttt{ERASE} nearly $9\times$ (9.5\% to 1.1\%). Switching \texttt{min} to \texttt{latest} drops accuracy $1.45$\,pp ($p\!=\!0.013$) at higher cost.
\item \textbf{Global Risk Projection.} Local gain instead of $\widehat{\Delta\mathcal{L}}_{\mathrm{global}}$ degrades accuracy, raises cost, and worsens AURC by $+41.6$ by probing non-leading clusters.
\end{itemize}

\subsection{Mechanism Analysis: Risk and Budget Allocation}

\textbf{Non-Uniform Budget Allocation.}
Stratifying all 3,388 instances post-hoc into \emph{Easy} and \emph{Hard} by Step-0 \texttt{Direct} correctness illustrates how A-GRC allocates compute.
\emph{Hard} instances end with $1.9\times$--$4.6\times$ as high final risk $\mathcal{L}^*$ as \emph{Easy} ones (0.1078 vs.\ 0.0234 on SSPro, 0.0502 vs.\ 0.0260 on MMB).
In the fast lane, \textbf{76.0\%} of \emph{Easy} SSPro (670/882) and \textbf{72.3\%} of \emph{Easy} MMB (1,004/1,389) halt after one \texttt{MOVE} at $1.36\times C_0$, retaining 98.81\% and 100.00\% accuracy on these initially correct queries (all \emph{Easy}: $1.44\text{--}1.47\times C_0$, 94.56\%--94.74\%).
Multi-step probing runs on 78.3\% of \emph{Hard} SSPro ($1.82\times C_0$ all \emph{Hard}, $1.95\times$ multi-step). Overall, A-GRC recovers 283 Step-0 errors (SSPro: 12 one-step, 187 multi-step, MMB: 2 one-step, 82 multi-step, net $+162$).

\textbf{Risk Stratification, Pareto Efficiency, and $\lambda$-Control.}
Fig.~\ref{fig:mechanism}(a) stratifies all 3,388 predictions by A-GRC's final ordinal risk $\mathcal{L}^*$: as risk rises, accuracy drops monotonically while token allocation increases on both benchmarks, confirming strong error discrimination.
Fig.~\ref{fig:mechanism}(b) places A-GRC on the empirical Pareto frontier of ScreenSpot-Pro, delivering higher observed accuracy than \texttt{BAMI} with 42.4\% fewer tokens.
Fig.~\ref{fig:mechanism}(c) traces monotonic budget scaling with non-decreasing accuracy across $\lambda \in \{0.25, 0.14, 0.075\}$, where $\lambda\!=\!0.25$ already beats \texttt{DiMo-GUI} and $\lambda\!=\!0.075$ edges above \texttt{BAMI}.

\subsection{Limitations and Future Work}

The counterfactual erasure probe uses a uniform square mask well suited to compact icons and toolbar controls, while shape-aware masking could further aid elongated widgets such as wide text fields.
Parallelized multi-view batching and embedding A-GRC as a lightweight safety gate in multi-step agents are natural extensions.

\section{Conclusion}

We presented Active Geometric Risk Control (A-GRC), a training-free, calibration-free framework for trustworthy, budget-aware black-box GUI grounding.
By framing spatial-equivariance cropping and counterfactual erasure as active verification probes inside a Noisy-OR and global Lagrangian control loop, A-GRC jointly improves accuracy, selective risk ranking, and compute efficiency.
Across 4,969 model--instance evaluations (3,388 Qwen3.5-9B, 1,581 DeepSeek-V4.1-Flash), A-GRC achieves top pooled or comparable accuracy to the strongest baseline while cutting visual-token or API-call cost by 42.3\%--45.4\%, led by gains on dense CAD, desktop, and creative apps.

{\footnotesize
\bibliographystyle{IEEEbib}
\bibliography{references}

@misc{gong2026geometricriskcontrolvisionlanguage,
    title        = {{Geometric Risk Control for Vision-Language Model OCR}},
    author       = {Weile Gong and Zijian Lu and Mingcai Chen and Yiping Zuo and Xin He and Weibei Fan},
    year         = {2026},
    howpublished = {arXiv:2603.19790}
}

@inproceedings{luo2025regionfocus,
    author    = {Tiange Luo and Lajanugen Logeswaran and Justin Johnson and Honglak Lee},
    title     = {{Visual Test-time Scaling for GUI Agent Grounding}},
    booktitle = {Proc. IEEE/CVF Int. Conf. Comput. Vis. (ICCV)},
    year      = {2025},
    pages     = {19989--19998}
}

@inproceedings{wu2025dimogui,
    title     = {{DiMo-GUI}: Advancing Test-time Scaling in {GUI} Grounding via Modality-Aware Visual Reasoning},
    author    = {Hang Wu and Hongkai Chen and Yujun Cai and others},
    booktitle = {Proc. Conf. Empir. Methods Nat. Lang. Process. (EMNLP)},
    year      = {2025},
    pages     = {26246--26256}
}

@inproceedings{li2025screenspotpro,
    author    = {Kaixin Li and Ziyang Meng and Hongzhan Lin and others},
    title     = {{ScreenSpot-Pro: GUI Grounding for Professional High-Resolution Computer Use}},
    booktitle = {Proc. 33rd ACM Int. Conf. Multimedia (MM)},
    year      = {2025},
    pages     = {8778--8786}
}

@inproceedings{zhang2026bami,
    author    = {Borui Zhang and Bo Zhang and Bo Wang and others},
    title     = {{BAMI: Training-Free Bias Mitigation in GUI Grounding}},
    booktitle = {Proc. IEEE/CVF Conf. Comput. Vis. Pattern Recognit. (CVPR)},
    year      = {2026},
    pages     = {34596--34605}
}

@inproceedings{zhang2026mvp,
    author    = {Yunzhu Zhang and Zeyu Pan and Zhengwen Zeng and Shuheng Shen and Changhua Meng and Linchao Zhu},
    title     = {{MVP: Multiple View Prediction Improves GUI Grounding}},
    booktitle = {Proc. IEEE/CVF Conf. Comput. Vis. Pattern Recognit. (CVPR)},
    year      = {2026},
    pages     = {27482--27492}
}

@inproceedings{liu2026drsgui,
    author    = {Yichao Liu and Huawen Shen and Liu Yu and Shiyu Liu and Zeyu Chen and Yu Zhou},
    title     = {{DRS-GUI: Dynamic Region Search for Training-Free GUI Grounding}},
    booktitle = {Proc. IEEE/CVF Conf. Comput. Vis. Pattern Recognit. (CVPR)},
    year      = {2026},
    pages     = {34606--34616}
}

@inproceedings{wu2025guiactor,
    author    = {Qianhui Wu and Kanzhi Cheng and Rui Yang and others},
    title     = {{GUI-Actor: Coordinate-Free Visual Grounding for GUI Agents}},
    booktitle = {Adv. Neural Inf. Process. Syst. (NeurIPS)},
    volume    = {38},
    pages     = {15101--15128},
    year      = {2025}
}

@inproceedings{li2026screenhaystack,
    title     = {{ScreenHaystack}: Finding Blind Zones in {GUI} Grounding},
    author    = {Chenyue Li and Xiaoxiao Sun and Yubo Deng and Qinlin Zhao and Serena Yeung-Levy and Yuhui Zhang},
    booktitle = {Proc. Conf. Empir. Methods Nat. Lang. Process. (EMNLP)},
    year      = {2026},
    pages     = {20821--20838}
}

@inproceedings{wang2025opencua,
    author    = {Xinyuan Wang and Bowen Wang and Dunjie Lu and others},
    title     = {{OpenCUA: Open Foundations for Computer-Use Agents}},
    booktitle = {Adv. Neural Inf. Process. Syst. (NeurIPS)},
    volume    = {38},
    pages     = {139756--139806},
    year      = {2025}
}

@inproceedings{chen2026jarvisgui,
    title     = {{JarvisGUI}: Towards Cross-Device {GUI} Agents with Dynamic Task Composition},
    author    = {Zixiang Chen and Yuheng Lu and Zihao Cheng and others},
    booktitle = {Proc. Conf. Empir. Methods Nat. Lang. Process. (EMNLP)},
    year      = {2026},
    pages     = {30688--30715}
}

@inproceedings{wang2026mmbenchgui,
    author    = {Xuehui Wang and Zhenyu Wu and JingJing Xie and others},
    title     = {{MMBench-GUI: A Unified Hierarchical Evaluation Framework for Multi-Platform GUI Agents}},
    booktitle = {Proc. IEEE/CVF Conf. Comput. Vis. Pattern Recognit. (CVPR)},
    year      = {2026},
    pages     = {6239--6248}
}

@misc{qwen3.5,
    title        = {{Qwen3.5}: Towards Native Multimodal Agents},
    author       = {{Qwen Team}},
    month        = {Feb.},
    year         = {2026},
    howpublished = {\url{https://qwen.ai/blog?id=qwen3.5}}
}

@inproceedings{hu-etal-2025-os,
    title     = {{OS Agents}: A Survey on {MLLM}-based Agents for Computer, Phone and Browser Use},
    author    = {Xueyu Hu and Tao Xiong and Biao Yi and others},
    booktitle = {Proc. 63rd Annu. Meeting Assoc. Comput. Linguist. (ACL)},
    year      = {2025},
    pages     = {7436--7465}
}

@inproceedings{geifman2017selective,
    author    = {Yonatan Geifman and Ran El-Yaniv},
    title     = {Selective Classification for Deep Neural Networks},
    booktitle = {Adv. Neural Inf. Process. Syst. (NeurIPS)},
    volume    = {30},
    year      = {2017}
}

@inproceedings{zhou2025aurc,
    author    = {Han Zhou and Jordy Van Landeghem and Teodora Popordanoska and Matthew B. Blaschko},
    title     = {A Novel Characterization of the Population Area Under the Risk Coverage Curve ({AURC}) and Rates of Finite Sample Estimators},
    booktitle = {Proc. 42nd Int. Conf. Mach. Learn. (ICML)},
    volume    = {267},
    pages     = {79226--79253},
    year      = {2025}
}

@inproceedings{zhao2026visualfeedback,
    author    = {Yu Zhao and Wei-Ning Chen and Huseyin A. Inan and others},
    title     = {Learning {GUI} Grounding with Spatial Reasoning from Visual Feedback},
    booktitle = {Proc. 43rd Int. Conf. Mach. Learn. (ICML)},
    volume    = {306},
    pages     = {161193--161218},
    year      = {2026}
}

@inproceedings{cheng-etal-2024-seeclick,
    author    = {Kanzhi Cheng and Qiushi Sun and Yougang Chu and others},
    title     = {{SeeClick}: Harnessing {GUI} Grounding for Advanced Visual {GUI} Agents},
    booktitle = {Proc. 62nd Annu. Meeting Assoc. Comput. Linguist. (ACL)},
    pages     = {9313--9332},
    year      = {2024}
}

@article{xu2025tag,
    author  = {Hai-Ming Xu and Qi Chen and Lei Wang and Lingqiao Liu},
    title   = {Attention-Driven {GUI} Grounding: Leveraging Pretrained Multimodal Large Language Models Without Fine-Tuning},
    journal = {Proc. AAAI Conf. Artif. Intell. (AAAI)},
    volume  = {39},
    number  = {8},
    year    = {2025},
    pages   = {8851--8859}
}

@inproceedings{angelopoulos2024conformal,
    author    = {Anastasios Angelopoulos and Stephen Bates and Adam Fisch and Lihua Lei and Tal Schuster},
    title     = {Conformal Risk Control},
    booktitle = {Proc. Int. Conf. Learn. Represent. (ICLR)},
    pages     = {55198--55218},
    year      = {2024}
}

@inproceedings{li2026groundingme,
    author    = {Rang Li and Lei Li and Shuhuai Ren and others},
    title     = {{GroundingME}: Exposing the Visual Grounding Gap in {MLLMs} through Multi-Dimensional Evaluation},
    booktitle = {Proc. IEEE/CVF Conf. Comput. Vis. Pattern Recognit. (CVPR)},
    pages     = {2412--2422},
    year      = {2026}
}

@inproceedings{li-etal-2026-many,
    author    = {Yunxiang Li and Xixin Wu and Helen M. Meng},
    title     = {How Many Pixels Is a Digit Worth? {Place-Aware} Coordinate Entropy for {GUI} Agent Confidence Estimation},
    booktitle = {Proc. Conf. Empir. Methods Nat. Lang. Process. (EMNLP)},
    year      = {2026},
    pages     = {10302--10315}
}

@inproceedings{wang2026safeground,
    author    = {Qingni Wang and Yue Fan and Xin Eric Wang},
    title     = {{SafeGround}: Know When to Trust {GUI} Grounding Models via Uncertainty Calibration},
    booktitle = {ICML Workshop on Trustworthy AI for Good (AI4GOOD)},
    year      = {2026}
}

@misc{feng2026coraconformalriskcontrolledagents,
    author       = {Yushi Feng and Junye Du and Qifan Wang and others},
    title        = {{CORA}: Conformal Risk-Controlled Agents for Safeguarded Mobile {GUI} Automation},
    year         = {2026},
    howpublished = {arXiv:2604.09155}
}

@misc{deepseekai2026deepseekv41flashpushinglimitskv,
    author       = {{DeepSeek-AI} and others},
    title        = {{DeepSeek-V4.1-Flash}: Pushing the Limits of {KV} Cache Compression},
    year         = {2026},
    howpublished = {arXiv:2609.19969}
}
}

\appendix
\setcounter{table}{0}
\setcounter{figure}{0}
\setcounter{algorithm}{0}
\renewcommand{\thesection}{\Alph{section}}
\renewcommand{\thetable}{S\arabic{table}}
\renewcommand{\thefigure}{S\arabic{figure}}
\renewcommand{\thealgorithm}{S\arabic{algorithm}}

\section{Cross-Backbone Generalization}
\label{app:cross}

\textbf{Protocol and Uniform Per-Call Accounting.}
We evaluate cross-backbone generalization for all six core methods on full ScreenSpot-Pro ($N\!=\!1{,}581$, zero API failures) with frozen \textbf{DeepSeek-V4.1-Flash-1017} (\texttt{deepseek-flash}, non-thinking mode), whose vision encoder caps image encoding at 1,024 tokens per image.
Under this capped-token encoder, we adopt a uniform per-call cost protocol: every single-image API request (including stitched side-by-side \texttt{COMPARE}) counts as one unit ($c(a)\!=\!1$ call) within a shared five-call budget ($B\!=\!5$ calls), with the spatial grid tolerance anchored to the 1,024-token cap ($\tau\!=\!0.028$).
A-GRC runs completely zero-tuning with the exact same hyperparameters as on Qwen3.5-9B ($\lambda\!=\!0.075$, $\mathcal{S}\!=\!\{0.60, 0.45, 0.35\}$, $r\!=\!0.045$, $\eta\!=\!0.34$).

\textbf{Main Comparison and Adaptive Risk Control.}
Table~\ref{tab:s_ds_main} reports full-benchmark performance across all six core methods.
Because compressing 4K screenshots within a 1,024-token cap introduces a severe full-screen resolution bottleneck, single-pass \texttt{Direct} accuracy drops sharply, magnifying the leverage of active visual evidence verification.
Under this tighter bottleneck, A-GRC delivers a \textbf{+23.66\,pp} gain over \texttt{Direct}, significantly outperforming \texttt{ScreenSeekeR} and \texttt{RegionFocus} with roughly 30\% fewer calls, edging above \texttt{DiMo-GUI} ($p\!=\!0.688$), and achieving comparable accuracy to \texttt{BAMI} ($p\!=\!0.580$) while cutting total visual API calls by \textbf{42.3\%} (4,340 vs.\ 7,524 calls, max 5 calls per query, zero budget violations) at more than double the marginal gain per extra call.
Calibration-free risk discrimination transfers directly, attaining an AURC of $383.1\!\times\!10^{-3}$ (vs.\ 422.5 random) and \textbf{68.35\% Acc@50} ($+10.60$\,pp over full coverage).
Consistent with Qwen3.5-9B, post-hoc \emph{Hard} instances ($n\!=\!1{,}042$) end with $3.4\times$ as high final risk $\mathcal{L}^*$ as \emph{Easy} instances ($n\!=\!539$, 0.1334 vs.\ 0.0396), while \textbf{86.3\%} of \emph{Easy} cases (465/539) halt in 1 step (2.00 calls, 96.77\% retention on initially correct queries, all \emph{Easy}: 2.18 calls, 92.76\%) and 66.8\% of \emph{Hard} cases run multi-step probing (3.04 calls across all \emph{Hard}, 3.55 on multi-step \emph{Hard}).

\newpage
\begin{table}[H]
\centering
\caption{Cross-backbone comparison on full ScreenSpot-Pro ($N\!=\!1{,}581$) using frozen DeepSeek-V4.1-Flash-1017 under a uniform 5-call budget (1 unit per single-image API request). Gray subscripts show 95\% grouped bootstrap CI half-widths. Gain/$\Delta$Call measures accuracy gain over Direct per extra call, and W/L ($p$) denotes paired A-GRC vs.\ baseline exact McNemar tests.}
\label{tab:s_ds_main}
\vspace{2pt}
\scriptsize
\setlength{\tabcolsep}{2.2pt}
\begin{tabular}{l c c c c}
\toprule
\textbf{Method} & \textbf{Acc (\%)} $\uparrow$ & \textbf{Calls} $\downarrow$ & \textbf{Gain/$\Delta$Call} $\uparrow$ & \textbf{A-GRC W/L ($p$)} \\
\midrule
Direct & $34.09\ci{2.3}$ & 1.00 & -- & 413/39 ($6.1\!\times\!10^{-80}$) \\
ScreenSeekeR & $50.66\ci{2.4}$ & 4.00 & 5.52 & 196/84 ($1.8\!\times\!10^{-11}$) \\
RegionFocus & $55.22\ci{2.3}$ & 3.79 & 7.58 & 159/119 (0.019) \\
DiMo-GUI & $57.31\ci{2.3}$ & \textbf{2.55} & \textbf{14.96} & 115/108 (0.688) \\
BAMI & $\mathbf{58.25}\ci{2.3}$ & 4.76 & 6.43 & 76/84 (0.580) \\
\midrule
\rowcolor{gray!10}
\textbf{A-GRC (Ours)} & $\underline{57.75}\ci{2.3}$ & \underline{2.75} & \underline{13.56} & -- \\
\bottomrule
\end{tabular}
\vspace{-4pt}
\end{table}

\textbf{Fine-Grained Domain and Element Breakdown.}
Table~\ref{tab:s_ds_break} disaggregates DeepSeek-V4.1-Flash-1017 accuracy across all six domains and both element types.
Gains are broad and substantial across every subset, peaking on dense desktop toolbars such as CAD ($+24.90$\,pp) and OS ($+32.14$\,pp, ahead of \texttt{BAMI}), while ranking second on six of the eight subsets at nearly half the visual-call budget of \texttt{BAMI}.
On Creative interfaces, \texttt{DiMo-GUI} benefits from aggressive single-step focusing under severe initial resolution loss, whereas A-GRC maintains balanced performance across all domains without backbone-specific tuning.

\begin{table}[H]
\centering
\caption{Fine-grained accuracy (\%) on ScreenSpot-Pro using DeepSeek-V4.1-Flash by domain, element type, and CAD suite (RF: RegionFocus, SS: ScreenSeekeR, DiMo: DiMo-GUI). Best and second-best are \textbf{bolded} and \underline{underlined}.}
\label{tab:s_ds_break}
\vspace{2pt}
\scriptsize
\renewcommand{\arraystretch}{0.94}
\setlength{\tabcolsep}{2.2pt}
\begin{tabular}{l c c c c c c}
\toprule
\textbf{Subset ($n$)} & \textbf{Direct} & \textbf{RF} & \textbf{SS} & \textbf{DiMo} & \textbf{BAMI} & \textbf{A-GRC} \\
\midrule
CAD (261) & 21.46 & 44.44 & 31.03 & 39.85 & \textbf{47.13} & \underline{46.36} \\
OS (196) & 29.08 & 60.71 & 52.55 & \textbf{62.24} & 59.69 & \underline{61.22} \\
Creative (341) & 29.33 & \underline{51.03} & 47.51 & \textbf{55.72} & 48.39 & 49.85 \\
Dev (299) & 32.78 & 55.85 & 52.17 & 58.86 & \textbf{59.53} & \underline{59.20} \\
Office (230) & 47.83 & 69.57 & 69.57 & 73.91 & \textbf{76.96} & \underline{74.78} \\
Scientific (254) & 46.46 & 53.94 & 54.72 & 56.69 & \textbf{63.39} & \underline{60.24} \\
\midrule
Text (977) & 42.68 & 67.14 & 62.54 & 69.40 & \textbf{71.24} & \underline{70.73} \\
Icon (604) & 20.20 & 35.93 & 31.46 & \textbf{37.75} & \underline{37.25} & 36.75 \\
\midrule
\multicolumn{7}{l}{\textit{CAD Software Breakdown (261)}} \\
Inventor (70) & 11.43 & 42.86 & 32.86 & 38.57 & \underline{50.00} & \textbf{51.43} \\
SolidWorks (77) & 2.60 & 31.17 & 9.09 & 19.48 & \underline{35.06} & \textbf{36.36} \\
Vivado (80) & 57.50 & 65.00 & 58.75 & \underline{66.25} & \textbf{68.75} & \underline{66.25} \\
AutoCAD (34) & 0.00 & \textbf{29.41} & 11.76 & \underline{26.47} & 17.65 & 11.76 \\
\bottomrule
\end{tabular}
\vspace{-4pt}
\end{table}

\begin{table*}[t]
\centering
\caption{Exact black-box prompt templates used across A-GRC stages.}
\label{tab:s_prompts}
\vspace{2pt}
\footnotesize
\setlength{\tabcolsep}{5pt}
\begin{tabular}{l p{14.0cm}}
\toprule
\textbf{Stage} & \textbf{Prompt Template} \\
\midrule
Initial (\texttt{Direct}) & \texttt{Locate the UI element described by the instruction in this screenshot. Instruction: \{q\}. Output ONLY the target center coordinate as [x, y] on a 0-1000 normalized grid (where [0, 0] is top-left and [1000, 1000] is bottom-right).} \\
\midrule
\texttt{MOVE} & Identical to \texttt{Direct}, applied to the context-preserving off-center crop at scale $s \in \mathcal{S}$, with outputs mapped back to full-screen space via the exact inverse affine transform. \\
\midrule
\texttt{ERASE} & \texttt{Locate the UI element described by the instruction in this screenshot. Instruction: \{q\}. Output ONLY [x, y] on a 0-1000 grid. If the target element has been erased or is no longer visible, output ONLY: NOT\_VISIBLE} \\
\midrule
\texttt{COMPARE} & Two side-by-side crops at scale $0.24$ (LEFT: red circle \texttt{A}, RIGHT: blue circle \texttt{B}). Prompt: \texttt{Instruction: \{q\}. The image shows two zoomed candidate regions side by side: LEFT (A, marked with a red circle) and RIGHT (B, marked with a blue circle). Identify the marked target and output ONLY a single letter: A or B.} \\
\bottomrule
\end{tabular}
\vspace{-4pt}
\end{table*}

\newpage
\section{Implementation Details, Prompts, and Hyperparameters}
\label{app:impl}

\textbf{Prompt Templates and Decoding.}
Table~\ref{tab:s_prompts} lists the black-box prompt templates across all stages of A-GRC.
Coordinate queries use the 0--1000 normalized grid, \texttt{ERASE} also permits \texttt{NOT\_VISIBLE}, and \texttt{COMPARE} returns \texttt{A} or \texttt{B}.
All API calls use greedy decoding (\texttt{temperature=0.0}, \texttt{top\_p=1.0}, 64 max tokens, or 8 for \texttt{COMPARE}) in non-thinking mode (\texttt{enable\_thinking=false} on Qwen3.5-9B, \texttt{thinking=\{type:disabled\}} on DeepSeek-V4.1-Flash-1017), while \texttt{seed=42} fixes local random baselines and grouped bootstrap resampling. Hosted remote inference can still exhibit minor run-to-run non-determinism across independent API evaluations.

\textbf{Hyperparameters and Physical Interpretation.}
Table~\ref{tab:s_hparams} summarizes all default hyperparameters in A-GRC together with their geometric or control-theoretic interpretation.
All values remain fixed identically across both benchmarks and both backbones.

\begin{table}[H]
\centering
\caption{Default hyperparameters of A-GRC and their physical meaning.}
\label{tab:s_hparams}
\vspace{2pt}
\scriptsize
\setlength{\tabcolsep}{2.5pt}
\begin{tabular}{l c p{3.9cm}}
\toprule
\textbf{Param.} & \textbf{Default} & \textbf{Physical / Control Meaning} \\
\midrule
$\mathcal{S}$ & $\{0.60, 0.45, 0.35\}$ & Coarse-to-fine \texttt{MOVE} crop scale ladder \\
$m$ & $0.50$ & Symmetric off-center crop margin \\
$\tau(I)$ & $\mathrm{clip}(C_0^{-1/2}, .014, .028)$ & Native vision-patch spatial tolerance \\
$\rho(I)$ & $\max(0.025, 1.5\,\tau(I))$ & Cluster merge radius ($\rho_{\min}, \gamma$) \\
$r$ & $0.045$ & Local \texttt{ERASE} patch half-width and escape radius \\
$s_{\mathrm{exp}}$ & $0.45$ & Pre-reserved \texttt{MOVE} scale after \texttt{ERASE} escape \\
$\sigma_0, \sigma_{\min}$ & $0.18, 0.01$ & Initial and floor spatial spread for \texttt{MOVE} retention \\
$\eta$ & $0.34$ & Expected escape yield of \texttt{ERASE}$\to$\texttt{MOVE} \\
$s_{\mathrm{cmp}}$ & $0.24$ ($\alpha\!=\!0.25, \delta\!=\!0.40$) & \texttt{COMPARE} crop scale and gain thresholds \\
$\lambda$ & $0.075$ & Single Lagrangian risk--budget slope \\
$T_{\max}$ & $5$ & Maximum outer controller horizon \\
\bottomrule
\end{tabular}
\vspace{-4pt}
\end{table}

\textbf{Hypothesis Bank Update and Inverse Affine Mapping.}
Algorithm~\ref{alg:s_bank} details how \texttt{MOVE} maps cropped predictions back to full-screen space and updates the spatial hypothesis bank $\mathcal{H}$.
Given a crop box $[x_1, y_1, x_2, y_2]$ with anchor $p_i$, a crop-space prediction $(u, v) \in [0,1]^2$ maps back via $\tilde{p}_t = (x_1 + u(x_2 - x_1),\, y_1 + v(y_2 - y_1))$.
Corroborated points within $\max(0.025, 1.5\,\tau(I))$ reinforce $H_i$ and refine its center via a fine-scale-weighted medoid, switching to the coordinate-wise median once at least three zoomed views agree.

\begin{algorithm}[H]
\caption{Spatial Hypothesis Bank Update (\texttt{MOVE})}
\label{alg:s_bank}
\begin{algorithmic}[1]
\REQUIRE Bank $\mathcal{H}$, target cluster $H_i$, crop box $[x_1, y_1, x_2, y_2]$, crop output $(u, v)$, tolerance $\tau(I)$
\STATE $\tilde{p}_t \leftarrow (x_1 + u(x_2 - x_1),\, y_1 + v(y_2 - y_1))$
\STATE $d_t \leftarrow \min_{p \in \mathcal{P}_i} \|\tilde{p}_t - p\|_2$ and compute $e_{\mathrm{inv}}^{(t)}$ via Eq.~(\ref{eq:e_inv})
\STATE $e_{\mathrm{inv}}(H_i) \leftarrow \min(e_{\mathrm{inv}}(H_i),\, e_{\mathrm{inv}}^{(t)})$
\IF{$d_t \le \max(0.025,\, 1.5\,\tau(I))$}
    \STATE Append $\tilde{p}_t$ to $\mathcal{P}_i$ and update $p_i$ (medoid, or median if $|\mathcal{P}_i^{\mathrm{zoom}}| \ge 3$)
\ELSIF{$\exists H_j \in \mathcal{H}$ with $\min_{p \in \mathcal{P}_j} \|\tilde{p}_t - p\|_2 \le \max(0.025, 1.5\,\tau(I))$}
    \STATE Merge $\tilde{p}_t$ into $H_j$ and update $p_j$
\ELSE
    \STATE Spawn new cluster $H_{\mathrm{new}}(\tilde{p}_t)$ in $\mathcal{H}$ with jump depth $h(H_i) + 1$
\ENDIF
\end{algorithmic}
\end{algorithm}

\begin{figure*}[t]
\centering
\includegraphics[width=0.85\textwidth]{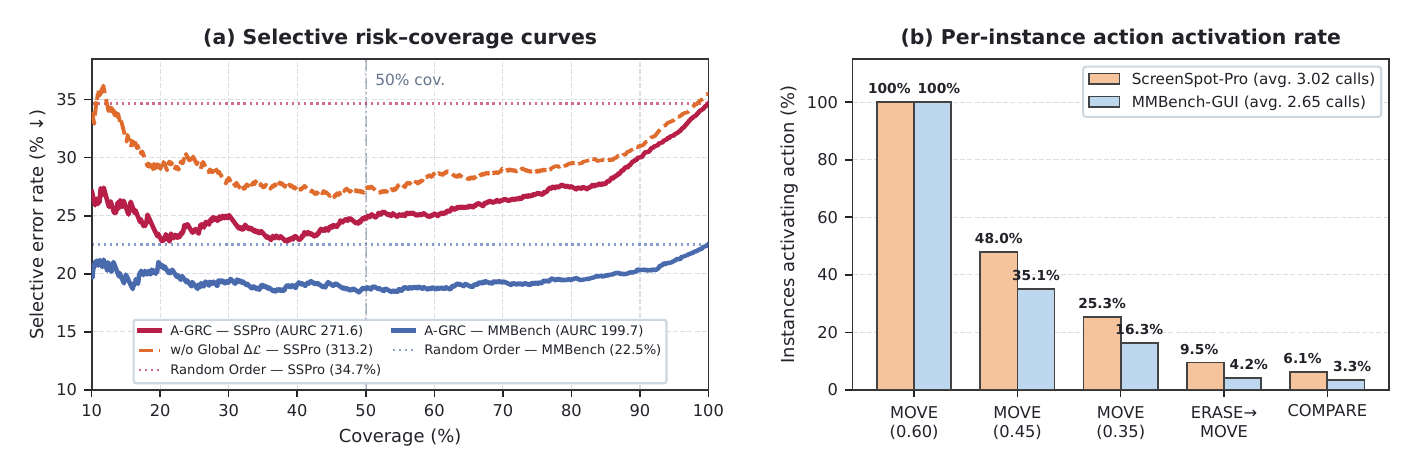}
\caption{\textbf{(a)} Selective risk--coverage curves on ScreenSpot-Pro ($N\!=\!1{,}581$) and MMBench-GUI L2-Advanced ($N\!=\!1{,}807$) using Qwen3.5-9B, comparing A-GRC against random ordering and \texttt{w/o Global} $\Delta\mathcal{L}$. \textbf{(b)} Per-instance activation rates of each visual action across both benchmarks.}
\label{fig:s_rc}
\vspace{-8pt}
\end{figure*}

\section{Fine-Grained Benchmarks, Risk--Coverage, and Action Statistics}
\label{app:stats}

\textbf{MMBench-GUI L2-Advanced Platform and Element Breakdown.}
Mirroring Table~\ref{tab:breakdown} of the main paper, Table~\ref{tab:s_mmbench} disaggregates Qwen3.5-9B accuracy across all six platforms and both element types.
A-GRC concentrates its advantages on visually dense desktop platforms and icon-heavy queries, tying \texttt{BAMI} on Windows and leading Linux, iOS, and Icon queries while cutting visual tokens by 45.4\% relative to \texttt{BAMI}.
Conversely, low-density Android screens are already near saturation under single-pass \texttt{Direct} inference, causing every zooming method to lose global context and illustrating why adaptive early stopping outperforms fixed zooming schedules.

\begin{table}[H]
\centering
\caption{Fine-grained accuracy (\%) on MMBench-GUI L2-Advanced (Qwen3.5-9B) by platform and element type. Best and second-best are \textbf{bolded} and \underline{underlined}.}
\label{tab:s_mmbench}
\vspace{2pt}
\scriptsize
\setlength{\tabcolsep}{2.2pt}
\begin{tabular}{l c c c c c c}
\toprule
\textbf{Subset ($n$)} & \textbf{Direct} & \textbf{RF} & \textbf{SS} & \textbf{DiMo} & \textbf{BAMI} & \textbf{A-GRC} \\
\midrule
Windows (272) & 63.24 & 63.60 & 65.07 & 65.07 & \textbf{68.01} & \textbf{68.01} \\
macOS (346) & 70.23 & 68.79 & 71.97 & 71.10 & \textbf{73.41} & \underline{72.83} \\
Linux (196) & \underline{65.82} & 62.24 & 64.80 & 63.78 & \underline{65.82} & \textbf{66.33} \\
Web (308) & 80.84 & 78.57 & 79.87 & 81.17 & \textbf{82.79} & \underline{82.14} \\
iOS (330) & \underline{86.06} & 84.85 & 83.03 & 84.55 & 84.55 & \textbf{86.97} \\
Android (355) & \textbf{87.89} & \underline{84.23} & 83.10 & 82.82 & \underline{84.23} & 82.54 \\
\midrule
Text (800) & \underline{82.75} & 80.25 & 81.25 & 81.00 & \textbf{82.88} & 82.12 \\
Icon (1,007) & 72.19 & 70.71 & 71.30 & 71.80 & \underline{73.29} & \textbf{73.78} \\
\bottomrule
\end{tabular}
\vspace{-4pt}
\end{table}

\newpage
\textbf{Risk--Coverage Curves and Action Distribution.}
Fig.~\ref{fig:s_rc}(a) plots selective risk--coverage curves on both benchmarks.
A-GRC lowers selective error below random ordering across intermediate coverages (R@50: 34.66\% to 24.81\% on SSPro, 22.52\% to 18.69\% on MMB), while removing global projection (\texttt{w/o Global} $\Delta\mathcal{L}$) degrades the curve.
Fig.~\ref{fig:s_rc}(b) and Table~\ref{tab:s_actions} report activation rates: \texttt{ERASE}$\to$\texttt{MOVE} triggers on 9.5\% (SSPro) and 4.2\% (MMB).
With 0\% horizon exhaustion, final exits partition mutually exclusively into direct \texttt{STOP} (93.9\% / 96.7\%), \texttt{STOP} then post-loop \texttt{COMPARE} (4.6\% / 2.4\%), and in-loop \texttt{COMPARE} (1.5\% / 0.9\%), giving 98.5\% (SSPro) and 99.1\% (MMB) outer-loop \texttt{STOP}.

\begin{table}[H]
\centering
\vspace{-4pt}
\caption{Per-instance activation rates (\%) and mean calls on Qwen3.5-9B. Mean counts (Direct, M$_{0.60}$, M$_{0.45}$, M$_{0.35}$, ERASE, COMP.) sum to $1.000{+}1.000{+}0.582{+}0.280{+}0.095{+}0.061{\approx}3.02$ (SSPro) and $1.000{+}1.000{+}0.401{+}0.172{+}0.042{+}0.033{\approx}2.65$ (MMB).}
\label{tab:s_actions}
\vspace{1pt}
\scriptsize
\renewcommand{\arraystretch}{0.90}
\setlength{\tabcolsep}{3.0pt}
\begin{tabular}{l c c c c c c}
\toprule
\textbf{Benchmark} & \textbf{Calls} & \textbf{M$_{0.60}$} & \textbf{M$_{0.45}$} & \textbf{M$_{0.35}$} & \textbf{ERASE} & \textbf{COMP.} \\
\midrule
ScreenSpot-Pro & 3.02 & 100.0 & 48.0 & 25.3 & 9.5 & 6.1 \\
MMBench-GUI & 2.65 & 100.0 & 35.1 & 16.3 & 4.2 & 3.3 \\
\bottomrule
\end{tabular}
\vspace{-6pt}
\end{table}

\textbf{Target-Size Stratification and Paired Significance.}
Table~\ref{tab:s_size_mcnemar} reports Qwen3.5-9B ScreenSpot-Pro accuracy by target area and paired McNemar W/L counts.
Gains peak on \textbf{Tiny} targets under 0.05\% of screen area ($+11.85$\,pp over \texttt{Direct}), confirming that active probing helps most on few-patch widgets.

\begin{table}[H]
\centering
\vspace{-4pt}
\caption{ScreenSpot-Pro accuracy (\%) by target area (top) and paired A-GRC W/L counts with exact McNemar $p$-values on Qwen3.5-9B (bottom). Table~\ref{tab:ablation} ablation W/L counts: 48/27 (w/o ERASE, $p\!=\!0.020$), 44/25 (w/o Noisy-OR, $p\!=\!0.029$), 51/28 (w/o Min, $p\!=\!0.013$), 55/41 (w/o Global, $p\!=\!0.184$), 39/36 (w/o COMPARE, $p\!=\!0.818$).}
\label{tab:s_size_mcnemar}
\vspace{1pt}
\scriptsize
\renewcommand{\arraystretch}{0.88}
\setlength{\tabcolsep}{2.8pt}
\begin{tabular}{l c c c c}
\toprule
\textbf{Target Area ($n$)} & \textbf{Direct} & \textbf{DiMo-GUI} & \textbf{BAMI} & \textbf{A-GRC} \\
\midrule
Tiny $<0.05\%$ (929) & 43.16 & 52.53 & \underline{54.25} & \textbf{55.01} \\
Small $[0.05\%, 0.2\%)$ (597) & 72.36 & 76.72 & \underline{78.39} & \textbf{79.23} \\
Medium+ $\ge 0.2\%$ (55) & 89.09 & \textbf{92.73} & \textbf{92.73} & 89.09 \\
\midrule
\textbf{A-GRC vs.\ Baseline} & \textbf{SSPro W/L} & \textbf{SSPro $p$} & \textbf{MMB W/L} & \textbf{MMB $p$} \\
\midrule
Direct & 199 / 48 & $5.0\!\times\!10^{-23}$ & 84 / 73 & 0.4249 \\
RegionFocus & 175 / 57 & $3.9\!\times\!10^{-15}$ & 119 / 73 & 0.0011 \\
ScreenSeekeR & 124 / 74 & 0.00047 & 83 / 51 & 0.0072 \\
DiMo-GUI & 90 / 54 & 0.0034 & 78 / 49 & 0.0127 \\
BAMI & 62 / 52 & 0.3994 & 47 / 48 & 1.0000 \\
\bottomrule
\end{tabular}
\vspace{-4pt}
\end{table}

\begin{figure*}[t]
\centering
\includegraphics[width=\textwidth]{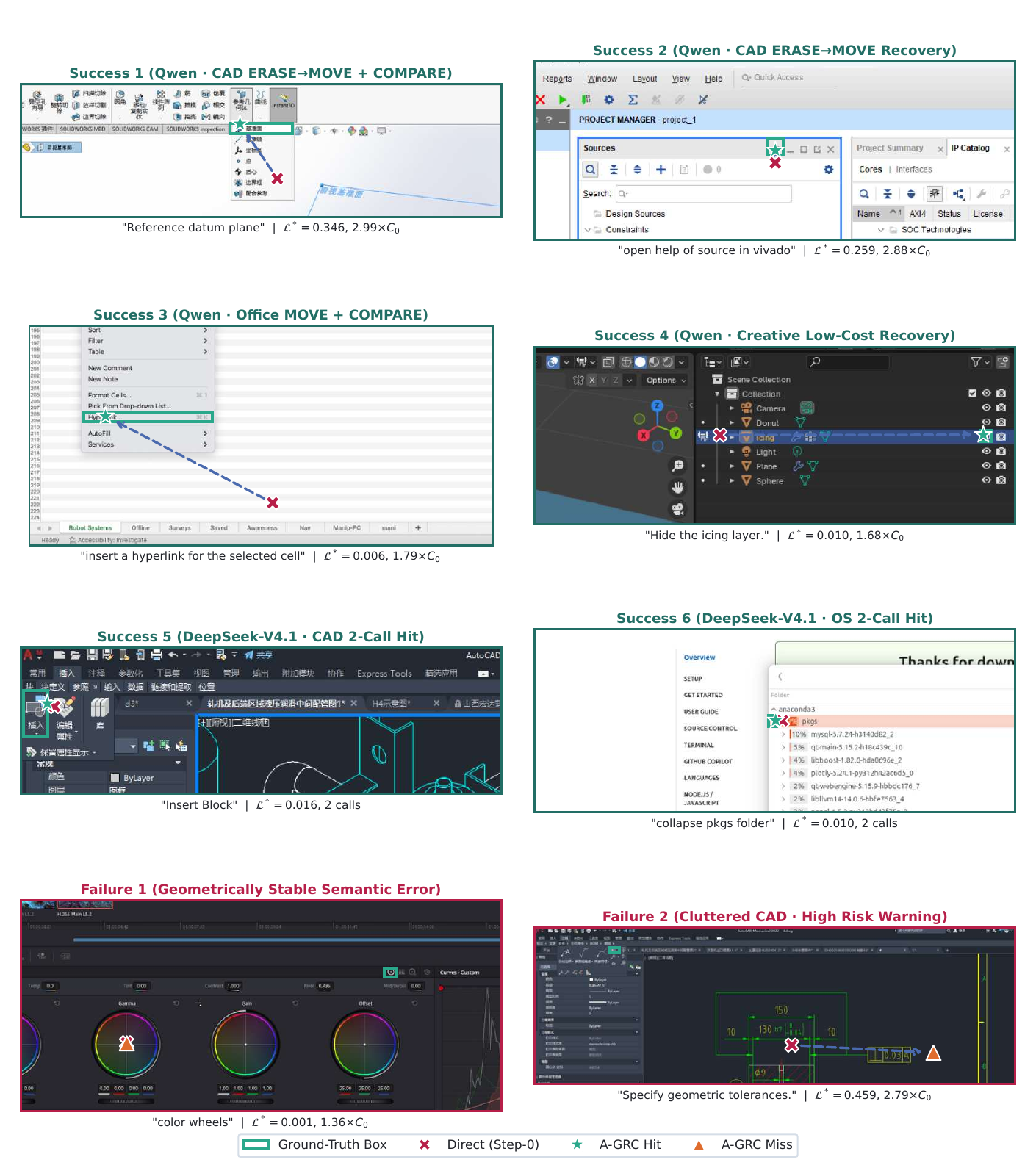}
\caption{Qualitative success (rows 1--3, covering Qwen3.5-9B across CAD/Office/Creative and zero-tuning DeepSeek-V4.1-Flash transfers) and failure (row 4) case studies on ScreenSpot-Pro. Teal boxes denote ground-truth targets, crimson crosses denote Step-0 \texttt{Direct} predictions, and teal stars / orange triangles denote A-GRC hits / misses.}
\label{fig:s_cases}
\vspace{-6pt}
\end{figure*}

\newpage
\section{Qualitative Success and Failure Case Studies}
\label{app:cases}

Fig.~\ref{fig:s_cases} visualizes six success recoveries across Qwen3.5-9B and DeepSeek-V4.1-Flash-1017 alongside two failure cases on ScreenSpot-Pro, highlighting representative trajectories from both modes:
\begin{itemize}
\setlength{\itemsep}{2pt}
\setlength{\parskip}{0pt}
\item \textbf{Success 1 (SolidWorks CAD, ``Reference datum plane'').} Both \texttt{Direct} and \texttt{BAMI} miss the dense CAD toolbar icon. A-GRC detects high initial instability, triggers \texttt{ERASE}$\to$\texttt{MOVE} to escape the false anchor, and confirms the true icon via terminal \texttt{COMPARE}.
\item \textbf{Success 3 (Excel, ``insert a hyperlink for the selected cell'').} Starting from an off-target \texttt{Direct} click, coarse-to-fine \texttt{MOVE} probing followed by \texttt{COMPARE} localizes the exact icon at $1.79\times C_0$ with near-zero risk ($\mathcal{L}^*\!=\!0.006$).
\item \textbf{Failure 1 (DaVinci Resolve, ``color wheels'').} The frozen VLM remains stably anchored on a visually similar yet semantically incorrect icon with minimal spatial drift ($\mathcal{L}^*\!=\!0.001$), leading to 1-step early stopping. In post-hoc stratification, low-risk errors ($\mathcal{L}^*\!\le\!0.01$) co-occur with higher non-\texttt{ERASE} rates than higher-risk errors ($\mathcal{L}^*\!>\!0.01$): 181/207 (87.4\%) vs.\ 244/341 (71.6\%) on ScreenSpot-Pro and 199/205 (97.1\%) vs.\ 169/202 (83.7\%) on MMBench-GUI, reflecting geometrically stable semantic errors.
\item \textbf{Failure 2 (AutoCAD, ``Specify geometric tolerances.'').} On a dense CAD ribbon, A-GRC invokes \texttt{ERASE} and \texttt{COMPARE}, and outputs a high risk score ($\mathcal{L}^*\!=\!0.459$) that flags the unresolved specialized symbol as unreliable for downstream execution.
\end{itemize}

\end{document}